\documentclass[11pt,a4paper]{article}
\usepackage[T1]{fontenc}
\usepackage{lmodern}
\usepackage[left=24mm,right=24mm,top=23mm,bottom=23mm,headheight=24pt,headsep=12pt,footskip=27pt]{geometry}
\usepackage{graphicx,xcolor,amsmath,amssymb,booktabs,tabularx,caption,fancyhdr}
\usepackage[numbers,sort&compress]{natbib}
\definecolor{ink}{HTML}{142F42}
\definecolor{accent}{HTML}{006E67}
\definecolor{mid}{HTML}{40596B}
\definecolor{rulegray}{HTML}{B9CBCE}
\usepackage[unicode,colorlinks=true,linkcolor=accent,citecolor=accent,urlcolor=accent,bookmarksnumbered=true]{hyperref}
\hypersetup{pdftitle={Learning Hip Moments for Exoskeletons from Simulated Muscle Forces},
pdfauthor={Yiyang He, Zhichun Zhou, Xiaonan Hou, Tao Xue, Ziwei Wang},
pdfsubject={Learning bilateral hip moments with synthetic labels and testing on wearable recordings}}
\providecommand{\doi}[1]{\href{https://doi.org/#1}{doi:\nolinkurl{#1}}}
\makeatletter
\renewcommand\section{\@startsection{section}{1}{0pt}{-2.3ex plus -.35ex minus -.18ex}{.9ex}{\color{ink}\sffamily\bfseries\fontsize{16}{18.5}\selectfont}}
\renewcommand\subsection{\@startsection{subsection}{2}{0pt}{-1.9ex plus -.3ex minus -.15ex}{.58ex}{\color{ink}\sffamily\bfseries\fontsize{12.3}{14.8}\selectfont}}
\renewcommand{\@seccntformat}[1]{\textcolor{accent}{\csname the#1\endcsname}\hspace{.67em}}
\makeatother
\renewcommand{\headrule}{\hbox to\headwidth{\color{rulegray}\leaders\hrule height .5pt\hfill}}
\fancypagestyle{opening}{\fancyhf{}\renewcommand{\headrule}{}\fancyfoot[R]{\footnotesize\sffamily\color{mid}\thepage}}
\newcommand{\Nm}{\ensuremath{\mathrm{N\,m}}}
\newcommand{\Nmkg}{\ensuremath{\mathrm{N\,m\,kg^{-1}}}}
\newenvironment{tabblock}[2]{\par\medskip\noindent\begin{minipage}{\linewidth}\captionof{table}{#1}\label{#2}\vspace{4pt}\centering\small}{\par\end{minipage}\par\smallskip}
\title{Learning Hip Moments for Exoskeletons\\from Simulated Muscle Forces}
\author{Yiyang He\textsuperscript{1,*}, Zhichun Zhou\textsuperscript{2,*}, Xiaonan Hou\textsuperscript{3}, Tao Xue\textsuperscript{4,\dag}, Ziwei Wang\textsuperscript{1,\dag}}
\date{}
\makeatletter
\renewcommand{\maketitle}{%
\thispagestyle{opening}
\noindent{\sffamily\bfseries\small\color{accent}PREPRINT}\par
\vspace{4pt}
{\color{accent}\hrule height 1.3pt}
\vspace{11pt}
{\noindent\raggedright\color{ink}\sffamily\bfseries\fontsize{19.8}{23.4}\selectfont
\@title\par}
\vspace{8pt}
{\noindent\large \@author\par}
\vspace{5pt}
{\small\color{mid}\setlength{\parindent}{0pt}
\textsuperscript{1}Department of Engineering, Lancaster University, Lancaster, UK\\
\textsuperscript{2}School of Software and Microelectronics, Peking University, Beijing, China\\
\textsuperscript{3}Lancaster University, Lancaster, UK\\
\textsuperscript{4}Department of Automation, Tsinghua University, Beijing, China\\[3pt]
\textsuperscript{*}Equal contribution.\qquad \textsuperscript{\dag}Corresponding authors\\
Tao Xue \enspace\href{mailto:xuetao16@mail.tsinghua.edu.cn}{xuetao16@mail.tsinghua.edu.cn}\qquad
Ziwei Wang \enspace\href{mailto:z.wang82@lancaster.ac.uk}{z.wang82@lancaster.ac.uk}\par}
\vspace{11pt}%
}
\makeatother
\renewenvironment{abstract}{%
  \par\noindent{\color{accent}\sffamily\bfseries Abstract\par}
  \vspace{3pt}\noindent\ignorespaces
}{\par}
\begin{document}
\hyphenpenalty=8500 \exhyphenpenalty=8500
\maketitle
\begin{abstract}
Hip exoskeletons can scale assistance to the moment a wearer generates at the hip. Training a wearable estimator usually requires synchronized recordings of movement and external forces. Can simulated muscles supply all the moment labels for training? We introduce SimHip, a method that uses 354 simulated muscles to track recorded movements with an unpowered hip exoskeleton. It generates wearable signals and bilateral hip moments from the same motion. We used these pairs to train a temporal convolutional network and selected its checkpoint using simulation alone. We then tested the frozen network on two public datasets. Across level and uphill walking trials from ten people, the mean correlation between our estimates and total hip moments from inverse dynamics was 0.916. Root mean square error averaged 0.245\,\Nmkg{} for SimHip, 0.486\,\Nmkg{} for a zero prediction and 0.168\,\Nmkg{} for the estimator recorded on the device. For the second dataset, we combined measured hip encoder angles with a virtual pelvis sensor derived from motion capture. Compared with predicting zero, SimHip reduced error during brisk walking but increased it during slow walking. Simulated moments supplied all the supervision needed to recover much of the walking waveform. The remaining error in magnitude matters for proportional assistance.
\end{abstract}

\vspace{6pt}
\noindent\textcolor{mid}{\small\textbf{Keywords}\quad Musculoskeletal simulation, hip moments, wearable sensing, exoskeletons}

\section{Introduction}
A hip exoskeleton can use a fraction of the estimated joint moment to assist the wearer \citep{molinaro2024unified,molinaro2024nature}. An error in sign can reverse the requested assistance. An error in magnitude changes how hard the motor works, even if the shape of the waveform looks right.

To obtain reference moments, a laboratory typically records body motion and external forces together and applies inverse dynamics \citep{delp2007opensim,seth2018opensim}. A motion archive may contain thousands of turns, starts and stops without the synchronized forces or wearable signals that this approach requires.

We ask whether a single simulated wearer can supply both sides of each training pair. Our method, SimHip, generates sensor readings and signed hip moments as a muscle controller follows recorded motions. We first test how accurately a network learns these labels. We then compare its estimates with reference moments in two datasets from public exoskeleton studies.

\clearpage
\section{From movement to supervision}
\subsection{What a simulation adds}
Synthetic gait data can expand training sets for movement analysis \citep{yamada2025gaits}. Bicer et al.\ trained with virtual inertial signals and found that errors increased on measured signals \citep{bicer2026}. Schneider et al.\ simulated muscle activation for motion analysis \citep{schneider2024mint}. Shi et al.\ used a simulated walker to predict ankle assistance during push off from the motion of the opposite leg \citep{shi2026contralateral}.

Our target is the continuous moment about each hip. Two opposing muscles can both be active while their moments nearly cancel. To retain the direction and magnitude of their combined action, we sum their signed mechanical contributions. This gives both hips a label at every control step, including when the foot is off the ground. The same simulation produces the sensor signals for a wearable estimator (Fig.~\ref{fig:pipeline}).

\par\medskip\noindent\begin{minipage}{\linewidth}\centering
\includegraphics[width=\linewidth]{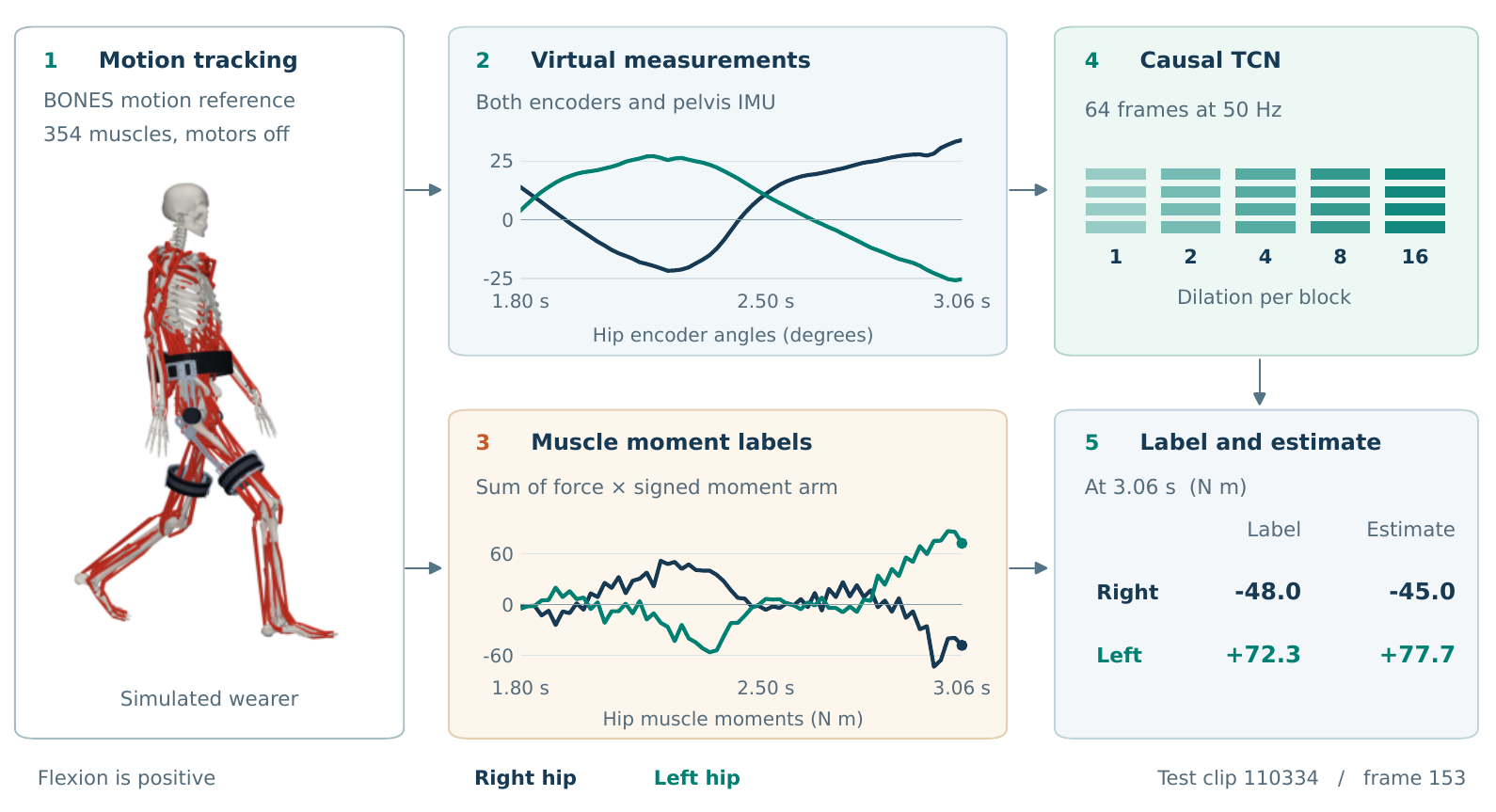}\par
\captionof{figure}{A sensor history and its last frame from a walking clip in the BONES test split. The upper branch supplies the temporal convolutional network (TCN) with sensor histories. The lower branch supplies training targets. The last box compares the two at the frame with the greatest difference in hip angles in this clip. Red lines show the simulated muscle paths. Positive moments indicate flexion and negative moments indicate extension.}\label{fig:pipeline}\end{minipage}\par\smallskip

\subsection{One wearer and two distinct models}
The teacher controls 354 muscle actuators using the simulated body state and the reference motion. The TCN sees the sensor history alone. Both motors remain unpowered during simulation. We kept wrist motion and disabled finger actuation in MyoFullBody354 \citep{caggiano2022myosuite,musclemimic2026}. We coupled an exoskeleton based on the N-HE1 design \citep{nhe1stm32} to the waist and thighs of the 84.27\,kg body. The device adds 2.02\,kg at the waist and 0.29\,kg per thigh. All movements use this geometry and the same virtual sensor placement.

\clearpage
\section{Generating signed hip moments}
\subsection{Motion references}
We used the SOMA collection in BONES \citep{bones_seed}. A take is one recording and may contribute an original clip and its mirror image. A hash of the actor identifier assigned the 522 source actors to training, validation and test splits of 428, 42 and 52 actors. We kept every take and its mirror in the same split.

The archive contained 142,220 entries from 71,132 takes. We set aside 28,369 entries that required support or loading absent from the scene. We fitted poses by inverse kinematics and checked joint limits, tracking of body positions and orientations, penetration and foot support. These checks removed 48,235 further entries, leaving 65,616 motion references.

\subsection{Training the teacher}
We adapted Muscle SuperMimic \citep{supermimic2026,musclesupermimic2026}. The initial policy and its input statistics came from 10,000 iterations on KIT motions \citep{mandery2016kit} distributed through AMASS \citep{amass2019} and retargeted by MuscleMimic \citep{musclemimic_data}. We started a new world model, value network, optimizers and replay buffer. The BONES stage used its training split for policy updates.

We ran 1,024 environments in mjlab \citep{mjlab2026}. After 200 iterations of dynamics training, a differentiable world model provided rollouts of 16 steps for policy updates. Eight terms scored tracking of joint and body positions, orientations and velocities. Their weighted sum \(R_{\rm track}\) had a maximum of 0.242. The training reward was \(R_{\rm track}-0.0484\,\bar a\), where \(\bar a\) averages muscle activation over the 354 actuators and ten integration steps. For the logs we divided the reward by 0.242. This gives the normalized tracking score minus \(0.2\,\bar a\).

We monitored 51 checkpoints on 512 BONES validation clips and 108 KIT clips. The highest completion count was 520 of 620 at iteration 86,000. We used the final policy at iteration 100,000 with exponentially averaged weights. It completed 517 of 620. During label collection it reached the end of 61,965 of the 65,616 references. On the same 512 BONES clips, completion changed from 418 during monitoring to 420 during collection. Eight individual outcomes changed.

\subsection{Muscle contribution to each hip}
The policy set excitations every 20\,ms. MuJoCo integrated the dynamics at 2\,ms intervals \citep{todorov2012mujoco}. For each hip flexion coordinate \(j\), we recorded the actuator component of the generalized force at the first force evaluation of the interval, before integration. With the motors off this equals
\begin{equation}
 m_j(t)=\sum_{i=1}^{354} b_{ij}\bigl(q(t)\bigr) F_i(t),\qquad j\in\{R,L\}.
 \label{eq:moment}
\end{equation}
Here \(q\) is the pose, \(b_{ij}\) is the signed transmission moment arm and \(F_i\) is the signed muscle actuator force, including its passive fibre contribution. Separate passive joint elements, external contacts and motor torques do not enter this sum. The resulting moment describes the muscle recruitment chosen by the teacher.

\clearpage
\section{Which histories supply labels?}
\subsection{Checking the force calculation}
We independently evaluated Eq.~\eqref{eq:moment} from one saved snapshot of 1,024 parallel environments. The largest absolute difference from the simulator across 2,048 hip values was \(3.17\times10^{-5}\)\,\Nm. This check tests the projection of a given set of muscle forces.

A second check recomputed forces on the CPU from stored states across the motion library. We flagged a sample if either hip differed by more than \(0.05\)\,\Nm{} plus 0.002 times the smaller absolute moment. Of 20,145,048 bilateral samples, 4,625 exceeded this tolerance. The largest discrepancy reached 347.26\,\Nm. We excluded all 4,263 affected clips from the main training, validation and test sets. The saved checks locate these discrepancies but leave their cause unresolved.

\subsection{Checking motion and support}
An endpoint required 64 consecutive valid frames in the same clip. For each hip, the root mean square angle error could not exceed \(8^\circ\) over this history. The mean error in planar root velocity could not exceed the larger of 0.15\,m/s and 30\% of mean reference speed.

Heel and toe sensor loads above 20\,N in sum indicated foot contact. The reference criterion was foot clearance below 2\,cm. We required the intersection divided by the union of the contact flags across feet and time to reach 0.65. For floor support, inverted support or an empty union, we used a mean normalized tracking score of at least 0.8 and a joint error of at most 0.30\,rad RMS in place of the contact criterion. Valid histories before an early termination could qualify.

\begin{tabblock}{Yield from the motion library. Each endpoint provides one history and two moments. Actor and take counts refer to eligible clips. Mirrors count as clips but share a source take.}{tab:yield}
\begin{tabular*}{\linewidth}{@{\extracolsep{\fill}}lrrrrr@{}}
\toprule
Split & References & Eligible clips & Actors & Takes & Endpoints\\
\midrule
Training & 53,291 & 46,309 & 399 & 26,033 & 8,957,327\\
Validation & 5,417 & 4,709 & 40 & 2,668 & 891,870\\
Test & 6,908 & 6,040 & 45 & 3,347 & 1,119,340\\
\bottomrule
\end{tabular*}
\end{tabblock}

\subsection{Cost of generating the data}
Screening and converting the references took 25.41 hours. After 25.7 minutes for the initial KIT policy, the BONES teacher collected 128.1 million transitions in 5.45 hours on one RTX 5090. Collecting and checking its labels took 8.06 active hours or 16.28 hours including an interruption. The rate of about 695 bilateral samples per active second includes discarded samples.

The training histories in Table~\ref{tab:yield} overlap. Selecting disjoint histories leaves 172,775 windows. Walking and running contributed 1.34 million and 0.99 million eligible endpoints. The remaining clips include turns, changes of posture and other movements.

\clearpage
\section{Learning from the simulated labels}
\subsection{Sensor input and network}
The estimator receives both hip motor angles and angular velocities, three components of pelvis angular velocity and three components of gravity direction in the pelvic frame. A validity flag and the sample interval accompany these ten channels. At 50\,Hz, the 64 frames span 1.26\,s from first to last. We standardized physical channels using statistics from the simulated training split. We weighted frames equally within each clip, versions equally within each take and takes equally overall.

We used the causal TCN architecture of Bai et al.~\citep{bai2018tcn} and the implementation released by Molinaro et al.~\citep{molinaro2024code}. Our network has five blocks with two convolutions each. The residual blocks use 80 channels, kernels of width five, weight normalization and rectified linear units. Dilation doubles from one to 16 across blocks. We zero pad the past beyond the 64 available frames. The 295,602 parameters map each history to two signed moments in \Nm.

\subsection{Fitting and selecting a checkpoint}
For each hip let \(e_t=(\hat m_t-m_t)/(25\,\mathrm{N\,m})\). The objective averages the unit Huber loss on \(e_t\) plus 0.1 times the same loss on \(e_t-e_{t-1}\). The preceding output uses the first 63 frames of the same window. We used AdamW \citep{loshchilov2019adamw}, seed 45, batches of 256, weight decay \(10^{-5}\), dropout 0.15 and a gradient norm limit of one. A cosine schedule reduced the learning rate from \(10^{-3}\) to \(10^{-5}\). We added sensor noise and encoder offsets and varied the interval feature from 18 to 22\,ms.

We gave equal weight to sampling by take and by motion family. We added draws for quiet periods and fast turns and limited the probability of a take to three times the uniform probability. Of 25.6 million draws, 13,182 came from five extra simulated transitions between movements by training actors. Reconstructing the sampler gave 7,018,129 distinct regular endpoints. We evaluated 50 checkpoints at intervals of 2,000 updates on a separate panel of 512 simulated validation clips. Update 100,000 had the lowest mean validation error of 15.37\,\Nm. Training including validation and saves took 62.35 minutes. We froze this network for all subsequent analyses.

\subsection{Sensitivity to screening}
We computed root mean square error (RMSE) within each hip and clip and then averaged hips and clips equally. The main set includes 161 interrupted clips with a qualifying prefix. Of the 6,040 eligible clips, 163 contributed fewer than ten endpoints. Pooling all endpoints before taking the square root gives 14.67\,\Nm. Table~\ref{tab:screen} separates two changes to the test set. Relaxing motion checks had the larger effect.

\begin{tabblock}{Test error with the same network. The first row uses the training criteria. The middle rows separate the effects of the two screening rules. All rows require a full history.}{tab:screen}
\begin{tabular*}{\linewidth}{@{\extracolsep{\fill}}llrrr@{}}
\toprule
Motion checks & Exclude on mismatch & Clips & Endpoints & RMSE (\Nm)\\
\midrule
Yes & Whole clip & 6,040 & 1,119,340 & 13.68\\
Yes & Affected sample & 6,388 & 1,220,561 & 13.84\\
No & Whole clip & 6,509 & 1,507,318 & 18.03\\
No & Affected sample & 6,878 & 1,642,198 & 18.17\\
\bottomrule
\end{tabular*}
\end{tabblock}

\clearpage
\subsection{Agreement with the teacher during a stride}
We selected forward walking, running and jogging loops from the last row of Table~\ref{tab:screen}. We required a mean reference speed above 0.30\,m/s, net displacement of at least 95\% of path length and mean forward velocity of at least 90\% of mean speed. We kept original clips with at least 25 valid endpoints. The 12 walks came from four actors and the 63 runs and jogs from 25 actors.

We delimited stance by a summed heel and toe load above 80\,N for at least eight samples, with both boundaries observed. A stride runs from one contact onset to the next on the same side. For the plot we required 0.35 to 2.50\,s per stride, at least three swing frames and a full history throughout. We divided moments by the simulated mass including the device (86.87\,kg).

\par\medskip\noindent\begin{minipage}{\linewidth}\centering
\includegraphics[width=\linewidth]{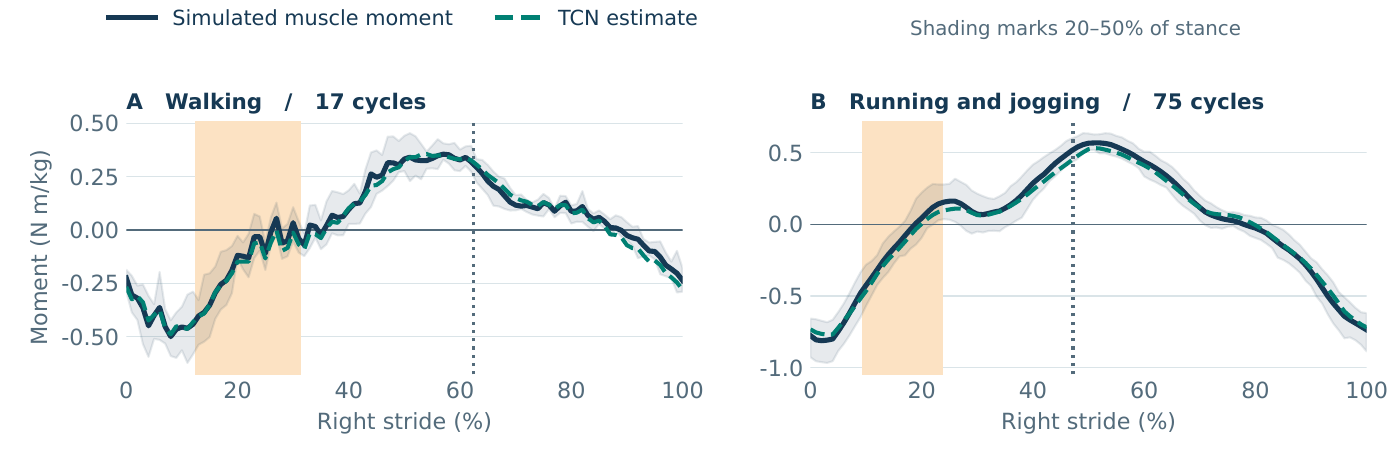}\par
\captionof{figure}{Right hip moments in the simulated test set. Lines give means across complete strides and the blue band gives the teacher's interquartile range. The dotted line marks mean toe off. Orange marks 20\% to 50\% of mean stance. We scored the original time series before rescaling strides for display.}\label{fig:stride}\end{minipage}\par\smallskip

We calculated Pearson correlation \(r\) separately for each hip on the original timeline and averaged sides and clips equally. Mean \(r\) was 0.929 for walking and 0.937 for running and jogging. In the middle of loading, from 20\% to 50\% of each stance, the teacher produced extension in 456 of 671 walking samples and 937 of 1,509 running samples. Among samples with a teacher magnitude of at least 0.2\,\Nmkg, the TCN matched its sign in 207 of 211 and 829 of 835 samples, respectively.

\subsection{What changes when the wearer is human?}
These comparisons test whether the network learned the simulator's output. Human recordings pose a different question. Inverse dynamics estimates the net moment required by motion and external loads. Passive tissues and an active device can contribute. We therefore report the target and sensor source for each public dataset. In both, positive values denote hip flexion.

\clearpage
\section{Replay with measured wearable signals}
\subsection{Dryad treadmill recordings}
We used all 20 unified control trials in the Phase 3 mechanics panel of Molinaro et al.\ \citep{molinaro2024unified,molinaro2024dryad}. Ten wearers each walked at 1.25\,m/s on level ground and up a \(5^\circ\) incline. The study team trained its estimator on paired signals and moments from 14 people. It used the encoder on the same side and inertial signals from the thigh and pelvis. We used the estimate logged on the device.

SimHip used both encoders and the backplate inertial measurement unit (IMU). We fixed the sensor rotation from standing gravity and the relation between horizontal acceleration and treadmill force in a separate participant (AB30). The gyroscope propagated gravity direction between accelerometer corrections. Backward differences and a causal 10\,Hz filter provided encoder velocities. We filtered angles and angular rates at 20\,Hz before sampling at 50\,Hz. We checked orientation with forces and optical kinematics. We kept both level trials with right encoder to optical correlations below 0.75. This calibration used no hip moment values.

\subsection{Comparison on a common time axis}
The device estimator targets total hip moment from inverse dynamics, including assistance. We converted signs to flexion positive and divided signed SimHip estimates by each person's mass \citep[Table~4]{molinaro2023thesis}. We omitted the first five seconds and required finite values for the references, both estimates and the device correction terms. This left 111,296 observations across hips on level ground and 111,538 uphill.

Within each trial and side we computed Pearson \(r\) at the recorded times and
\[
 \mathrm{RMSE}=\sqrt{\frac{1}{n}\sum_{t=1}^{n}\bigl(\hat m_t-m^{\rm ref}_t\bigr)^2}.
\]
We averaged sides and then people equally. The combined row in Table~\ref{tab:dryad} weights both conditions equally within each person. An estimate fixed at zero measures how much error would remain if we ignored every sensor. For paired differences we resampled whole participants 20,000 times with replacement and report the 2.5th and 97.5th percentiles.

\begin{tabblock}{Dryad total hip moment. Errors are in \Nmkg. The gap is SimHip RMSE minus logged RMSE with a paired 95\% interval. The zero predictor has no defined correlation.}{tab:dryad}
\begin{tabular*}{\linewidth}{@{\extracolsep{\fill}}lrrrrrl@{}}
\toprule
& Zero & \multicolumn{2}{c}{SimHip} & \multicolumn{2}{c}{Logged} & \\
Condition & RMSE & RMSE & \(r\) & RMSE & \(r\) & Gap [95\% interval] \\
\midrule
Level & 0.427 & 0.227 & 0.909 & 0.169 & 0.936 & \(0.058\ [0.023,0.091]\)\\
Uphill & 0.545 & 0.263 & 0.922 & 0.167 & 0.957 & \(0.096\ [0.053,0.140]\)\\
Both & 0.486 & 0.245 & 0.916 & 0.168 & 0.946 & \(0.077\ [0.040,0.114]\)\\
\bottomrule
\end{tabular*}
\end{tabblock}

SimHip reached a mean \(r=0.916\) (95\% interval 0.905 to 0.927) and reduced RMSE relative to zero for every wearer in each condition. The mean reduction was 0.241\,\Nmkg{} (95\% interval 0.206 to 0.273). The logged estimator had lower combined error than SimHip in nine of ten people. The average signed error was \(+0.055\)\,\Nmkg. For an 80\,kg wearer, 0.245\,\Nmkg{} corresponds to an error scale of 19.6\,\Nm.

\clearpage
\subsection{Biological moment and direction under load}
To approximate the biological contribution, we accounted for device torque using the motor model in \citet[p.~89, Eqs.~(12)--(16)]{molinaro2023thesis}. Let \(J\) denote the published total extension moment in \Nmkg, \(M\) body mass in kg, \(T\) actuator torque inferred from current and \(v,a\) encoder velocity and acceleration in the device convention. In SI units, the estimated biological flexion moment is
\[
 m^{\rm bio}=-MJ+T-0.00972a-0.01296v .
\]
The coefficients use inertia and damping estimates from a similar motor. We filtered each backward difference at 10\,Hz on the 200\,Hz timeline. Against this proxy after division by \(M\), SimHip had \(r=0.915\) and RMSE 0.247\,\Nmkg. The unchanged logged estimate scored 0.178 and the zero prediction 0.421\,\Nmkg. Both comparisons share the same inverse dynamics signal.

We checked sign during 20\% to 50\% of each stance. We required vertical force above 80\,N for at least 150\,ms, both contact boundaries and a proxy magnitude of at least 0.2\,\Nmkg. On level ground, SimHip identified 9,369 of 10,813 extension samples and 35 of 124 flexion samples. Only four people contributed flexion samples. Uphill, all 14,741 samples indicated extension and SimHip identified 14,414. Always choosing extension would score 98.9\% on level ground and 100\% uphill, above the respective pooled accuracies of 86.0\% and 97.8\%.

\subsection{From estimates to requests}
We applied a gain of 0.2, a delay of 100\,ms and a causal second order Butterworth filter at 10\,Hz \citep{molinaro2024unified}. Each 50\,Hz estimate was held for four samples at 200\,Hz. This offline calculation used no additional gate or saturation.

\par\medskip\noindent\begin{minipage}{\linewidth}\centering
\includegraphics[width=.91\linewidth]{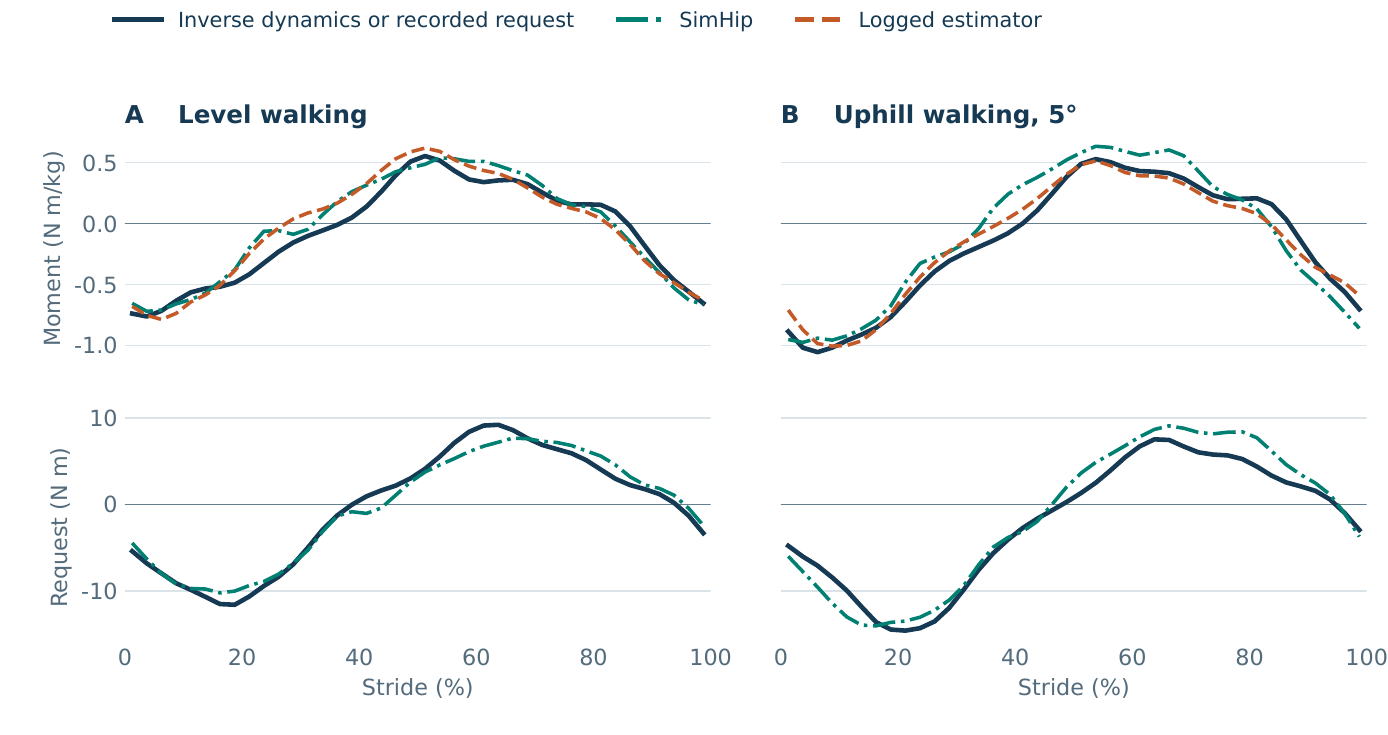}\par
\captionof{figure}{Moment estimates and assistance requests from the Dryad recordings \citep{molinaro2024dryad}. The upper panels use the total inverse dynamics reference. The lower panels use the logged request generated from the device estimator. We averaged 40 phase bins over cycles, sides and people in that order. There were 2,049 complete limb cycles on level ground and 1,982 uphill.}\label{fig:dryad}\end{minipage}\par\smallskip

\clearpage
The SimHip requests in Fig.~\ref{fig:dryad} tracked the logged requests with \(r=0.939\) on level ground and \(r=0.940\) uphill. RMSE was 2.97 and 3.56\,\Nm. Applying the same 50\,Hz approximation to the logged estimator itself left errors of 0.51 and 0.61\,\Nm. These values quantify agreement with a command generated by the original controller. Delivered torque would require a separate measurement.

\section{Replay across activities with a second device}
\subsection{Measured encoders and a virtual pelvis IMU}
The Georgia Tech Phase 3 data cover ten wearers, 66 conditions and 28 task groups \citep{molinaro2024nature,molinaronaturedata}. We used measured hip encoders and causal velocity estimates. The six pelvis features came from a virtual IMU derived from motion capture, which also informed the reference. The recorded estimator used additional sensors, including knee and insole measurements. The recorded estimate already includes delay compensation. We kept the published timestamps. The alignment in the study code for fresh network outputs is a separate step \citep{molinaro2024code}.

The target was the published biological hip moment after accounting for device interaction. We normalized SimHip outputs by the mass in each trial's static model, including the device. We verified this convention against the published moment and interaction terms. For BT18 and BT24 the summary masses differed from the static files. We used the trial records consistently.

\subsection{Common observations}
Each history required 64 valid frames including optical hip angles and published velocities. We applied activity flags per side and kept samples shared by the reference and all archived estimates. Five of 1,504 recorded sides had fewer than 20 comparable samples. We retained 1,359,532 samples from 751 of 752 records. Within each task we averaged available sides, repeated trials, conditions and people in order. We observed 652 of 660 participant and condition pairs. The last row of Table~\ref{tab:gt} weights all 28 groups equally.

\begin{tabblock}{Georgia Tech biological hip moments. The first seven rows show selected conditions. The final row includes every task group. Errors and signed bias (estimate minus reference) are in \Nmkg.}{tab:gt}
\begin{tabular*}{\linewidth}{@{\extracolsep{\fill}}lrrrrrrr@{}}
\toprule
& & Zero & \multicolumn{3}{c}{SimHip} & \multicolumn{2}{c}{Logged}\\
Condition & People & RMSE & RMSE & \(r\) & Bias & RMSE & \(r\)\\
\midrule
Walk 0.6 m/s & 10 & 0.169 & 0.240 & 0.620 & 0.058 & 0.102 & 0.838\\
Walk 1.2 m/s & 9 & 0.306 & 0.225 & 0.885 & 0.068 & 0.114 & 0.946\\
Walk 1.8 m/s & 9 & 0.548 & 0.279 & 0.926 & 0.103 & 0.144 & 0.974\\
Run 2.0 m/s & 9 & 0.639 & 0.392 & 0.853 & 0.178 & 0.159 & 0.976\\
Run 2.5 m/s & 9 & 0.772 & 0.461 & 0.872 & 0.227 & 0.174 & 0.983\\
Shuffle & 9 & 0.183 & 0.228 & 0.508 & 0.059 & 0.108 & 0.842\\
Start and stop & 10 & 0.231 & 0.230 & 0.687 & 0.064 & 0.106 & 0.887\\
\midrule
All 28 groups & 10 & 0.405 & 0.348 & 0.488 & 0.069 & 0.160 & 0.870\\
\bottomrule
\end{tabular*}
\end{tabblock}

\clearpage
\subsection{Slow walking, brisk walking and stopping}
At 1.8\,m/s SimHip followed the waveform more closely than at 1.2\,m/s, yet its absolute error was larger. Signal amplitude explains part of this distinction. The RMS reference itself rose from 0.306 to 0.548\,\Nmkg. At 0.6\,m/s, SimHip exceeded the zero predictor by 0.072\,\Nmkg{} (95\% interval 0.038 to 0.106). At 1.8\,m/s it reduced error by 0.269\,\Nmkg{} (0.209 to 0.319). The network also struggled with shuffling, where its error exceeded the zero predictor by 0.045\,\Nmkg. At 1.2\,m/s, switching the reference to the total moment gave \(r=0.878\) and RMSE 0.226\,\Nmkg, close to the Dryad level walking values.

Across ten start and stop records, mean correlation reached 0.687. The paired difference in RMSE from zero was \(-0.002\)\,\Nmkg{} (95\% interval \(-0.030\) to \(0.027\)). Figure~\ref{fig:stop} shows how direction can differ between sides when movement slows.

\par\medskip\noindent\begin{minipage}{\linewidth}\centering
\includegraphics[width=\linewidth]{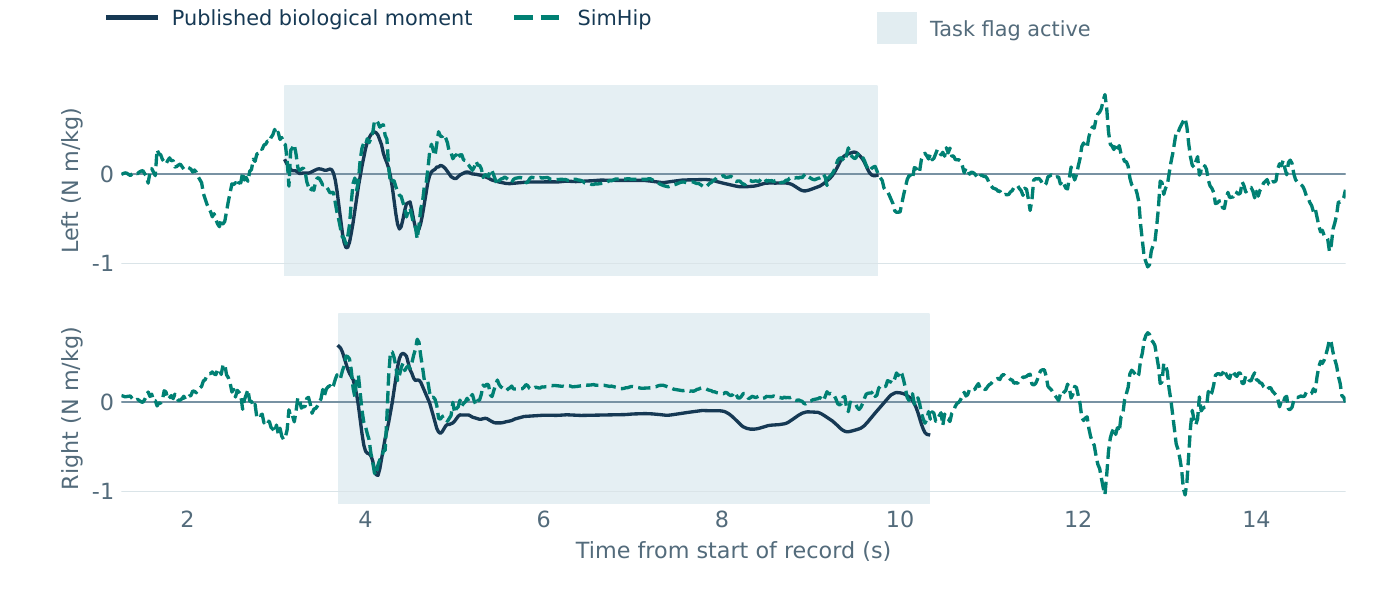}\par
\captionof{figure}{The beginning of the BT22 start and stop recording from the Georgia Tech dataset \citep{molinaronaturedata}. The first estimate occurs at 1.26\,s. Shading shows the published task flags. Reference curves end where the published values are missing. The full recording contributes to the score.}\label{fig:stop}\end{minipage}\par\smallskip

During a quiet interval from 6.0 to 7.5\,s, mean absolute hip speeds were 0.008\,rad/s on the right and 0.019\,rad/s on the left. Mean right hip moment was \(+0.171\)\,\Nmkg{} for SimHip and \(-0.145\)\,\Nmkg{} for the reference. The left estimates and reference both averaged about \(-0.079\)\,\Nmkg. A nearly constant encoder angle can accompany muscle activity that balances gravity. Here the two sources disagreed even on the direction of the right moment.

\subsection{What changes across tasks?}
Across all 28 groups, SimHip reduced mean RMSE by 0.057\,\Nmkg{} relative to zero (95\% interval 0.032 to 0.077). It improved on zero in 18 groups. The logged estimator had lower mean error in every group. Its average advantage was 0.188\,\Nmkg{} (0.173 to 0.203). We used the same participant resampling procedure as for Dryad, keeping each person's records together across tasks.

\clearpage
\section{Discussion}
\subsection{What can simulation replace?}
SimHip supplied every moment label used to fit a wearable estimator and to select its checkpoint. The network recovered much of the variation in measured walking records from a physical device. For researchers with a motion archive, this provides a way to build training pairs without collecting synchronized human kinetics for each motion.

\par\medskip\noindent\begin{minipage}{\linewidth}\centering
\includegraphics[width=\linewidth]{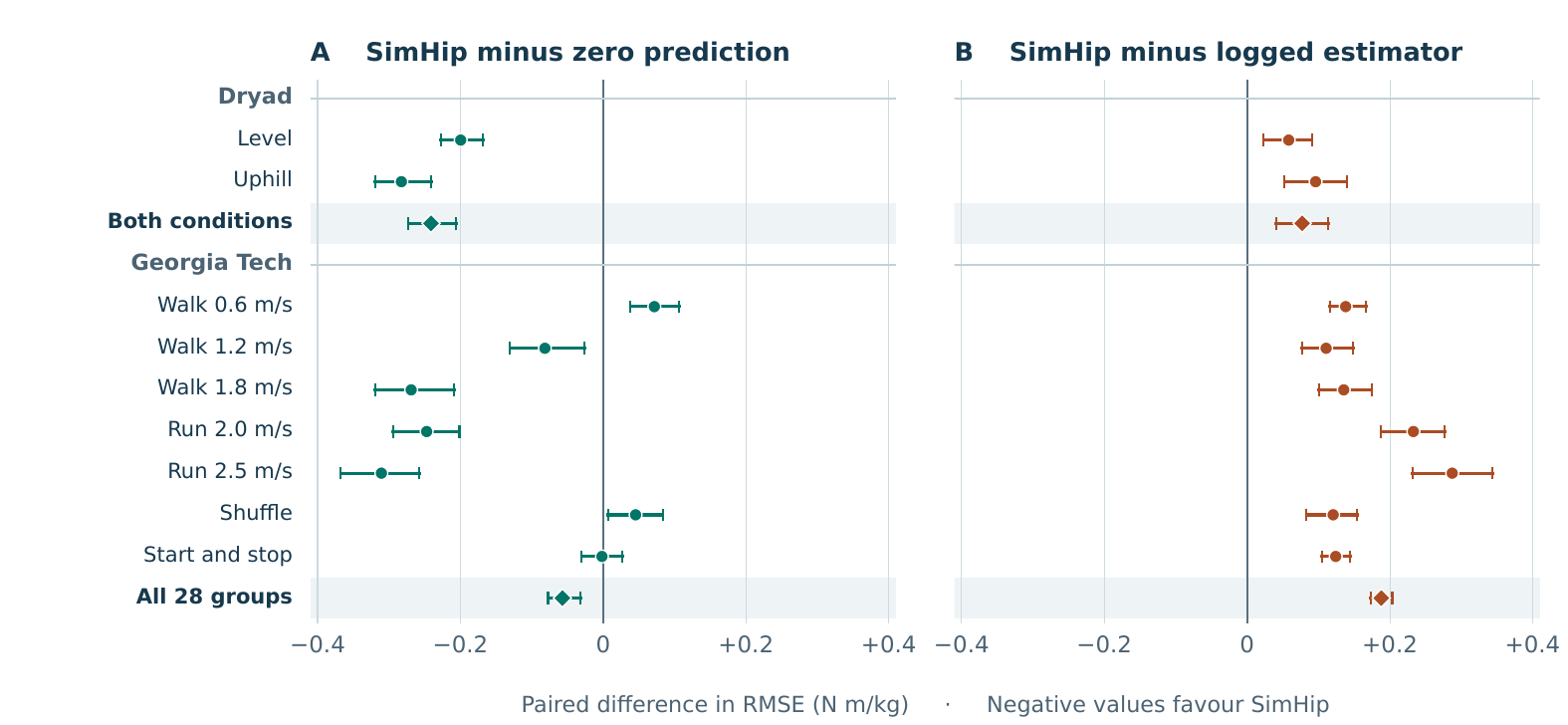}\par
\captionof{figure}{Participant differences in error. Points show mean paired differences and bars give 95\% bootstrap intervals. Diamonds summarize conditions within each study. In A, values below zero indicate a reduction in error relative to ignoring the sensors. In B, values above zero favour the recorded estimator. Dryad uses total hip moment and Georgia Tech uses the biological reference.}\label{fig:paired}\end{minipage}\par\smallskip

The comparisons in Fig.~\ref{fig:paired} answer different questions. The zero comparator sets the scale of each task. Its error grows with the magnitude of the reference. The comparison with a working device shows how much accuracy remains to be gained. SimHip and the device estimators differed in their sensors, training procedures and moment definitions. The errors cannot isolate the effect of changing the label source.

\subsection{Why waveform agreement is insufficient}
Pearson correlation is unchanged by an offset or a positive rescaling. The Dryad correlation of 0.916 can therefore coexist with a substantial magnitude error. With a gain of 0.2, the error scale for an 80\,kg wearer corresponds to 3.92\,\Nm{} before filtering. The predominance of extension during loading also masks direction errors. On level ground the model identified only 28.2\% of the 124 flexion samples in this window.

\clearpage
\subsection{From a simulated muscle moment to a human reference}
The teacher can match a trajectory using different combinations of contact forces and muscle recruitment. The projection check verifies the calculation for one such combination. Inverse dynamics in a human recording estimates the net effect of several structures. A network that learns regularities across many simulated motions may predict a smooth waveform even when a particular simulated contact is wrong. The external replays test the final estimator. They do not pair simulated and human muscle forces for the same stride.

The teacher used one body, one device and one sensor placement. Retargeting many actors to that body varies the movement without varying its mechanics. The TCN received labels from overlapping windows and mirrored takes. Its sample count measures data production. Multiple clips can describe the same task. The public comparisons are retrospective. We chose the network to report and the highlighted conditions after examining replay results. The exploratory intervals reflect differences among participants within a dataset, without adjustment for multiple comparisons. They do not capture variation across training seeds or the choice of conditions.

\subsection{A direct test of label substitution}
A direct comparison would hold the network, sensor channels, target definition, training budget and test participants fixed. One training set would use paired human labels and another would use simulated labels for the same movement conditions. Measuring the error as human labels are added would show how much annotation can be saved at a given accuracy. To test whether simulation preserves accuracy, that study should set the largest acceptable increase in error before testing. We plan to assess the physical N-HE1 with synchronized torque and physiological measurements after ethics approval.

\section{Conclusion}
Simulated muscle forces provided all the moment labels needed to train and select one bilateral TCN. The resulting estimates reduced error for all ten Dryad wearers during level and uphill walking compared with predicting zero. Errors remained larger than those of the recorded estimators and varied with the activity. Simulation can therefore supply the training labels for an estimator of walking waveforms. Whether it preserves the accuracy of human supervision under matched conditions remains open.

\section*{Data and reproducibility}
We used the cited BONES and KIT derivatives, Muscle SuperMimic revision \texttt{8a6244b0178e} and two public human datasets. Tables~\ref{tab:dryad} and~\ref{tab:gt} report replay scores. Figure~\ref{fig:paired} shows paired differences. No new participant data were collected.

\section*{Acknowledgments}
\noindent\href{https://bones.studio/}{Motion Data by Bones Studio}. We used the SOMA motion references provided by NVIDIA in the BONES release.
The authors used OpenAI Codex to draft and revise text throughout the manuscript and to assist with numerical checks and plotting code for the tables and figures.
\clearpage
\begingroup
\raggedright
\bibliographystyle{unsrtnat}
\bibliography{references}
\endgroup
\end{document}